\documentclass{article}

\usepackage{spconf}
\usepackage[T1]{fontenc}
\usepackage{amsmath,amssymb}
\usepackage{newtxtext,newtxmath}
\usepackage{booktabs}
\usepackage{array}
\usepackage{tabularx}
\newsavebox{\baselinetablebox}
\newlength{\foundationtablewidth}
\usepackage{graphicx}
\usepackage[table]{xcolor}
\definecolor{tablelavender}{RGB}{242,242,255}
\usepackage{xspace}
\usepackage{url}
\usepackage{balance}

\newcommand{\tableformat}{%
  \setlength{\heavyrulewidth}{0.8pt}%
  \setlength{\lightrulewidth}{0.4pt}%
  \setlength{\cmidrulewidth}{0.4pt}%
}
\newcommand{\method}{\mbox{\textsc{FoundationLoc}}\xspace}
\newcommand{\FoundationAP}{0.8947}
\newcommand{\FoundationBoundaryF}{0.6833}
\newcommand{\FoundationParams}{0.620}
\newcommand{\DualAP}{0.8796}
\newcommand{\DualBoundaryF}{0.6704}
\newcommand{\DualParams}{0.537}
\newcommand{\FoundationDualDelta}{+0.0151}
\newcommand{\FoundationDualLower}{+0.0129}
\newcommand{\FoundationDualUpper}{+0.0173}

\newcommand{\FoundationBoundaryDelta}{+0.0129}

\newcommand{\LogitMeanAP}{0.8745}
\newcommand{\ProbabilityMeanAP}{0.8732}
\newcommand{\FoundationLogitDelta}{+0.0202}
\newcommand{\FoundationLogitLower}{+0.0181}
\newcommand{\FoundationLogitUpper}{+0.0223}
\newcommand{\FoundationProbabilityDelta}{+0.0215}
\newcommand{\FoundationProbabilityLower}{+0.0194}
\newcommand{\FoundationProbabilityUpper}{+0.0235}
\newcommand{\HiddenFieldAP}{0.8687}
\newcommand{\ScalarMinusHidden}{0.0260}
\newcommand{\ScalarHiddenLower}{+0.0242}
\newcommand{\ScalarHiddenUpper}{+0.0279}
\newcommand{\ScalarHiddenSeeds}{5/5}
\newcommand{\GoodNewsFoundationAP}{0.9735}
\newcommand{\GoodNewsHiddenAP}{0.9785}

\newcommand{\NetCorrectedUnitsMean}{44,961}

\newcommand{\PredictiveAP}{0.8720}
\newcommand{\PredictiveBoundaryF}{0.6665}
\newcommand{\FieldParams}{0.436}
\newcommand{\FinalOnlyAP}{0.7984}
\newcommand{\FinalOnlyBoundaryF}{0.5715}
\newcommand{\OrdinaryDualAP}{0.8635}
\newcommand{\DepthSetAP}{0.8474}
\newcommand{\DepthSetBoundaryF}{0.6353}
\newcommand{\TunedLensAP}{0.8606}
\newcommand{\TunedLensBoundaryF}{0.6553}
\newcommand{\TunedLensParams}{0.433}
\newcommand{\SemanticRepeatedAP}{0.8663}
\newcommand{\SemanticRepeatedBoundaryF}{0.6580}
\newcommand{\SeqXGPTStyleAP}{0.7119}
\newcommand{\SeqXGPTStyleParams}{0.841}
\newcommand{\AdaLocAP}{0.7903}
\newcommand{\AdaLocParams}{356.4}
\newcommand{\DeBERTaCRFAP}{0.8666}
\newcommand{\DeBERTaCRFBoundaryF}{0.6092}
\newcommand{\DeBERTaCRFParams}{184.8}
\newcommand{\RoBERTaCRFAP}{0.7435}
\newcommand{\RoBERTaCRFBoundaryF}{0.4567}
\newcommand{\RoBERTaCRFParams}{125.3}
\newcommand{\GigaFairParams}{7.974}
\newcommand{\GigaFairVisualAP}{0.8408}

\newcommand{\DAGFoundationAP}{0.8230}
\newcommand{\DAGMatchedAP}{0.7012}

\newcommand{\DAGFoundationMatchedDelta}{+0.1217}
\newcommand{\DAGFoundationMatchedLower}{+0.1180}
\newcommand{\DAGFoundationMatchedUpper}{+0.1254}

\newcommand{\DAGFoundationAdaDelta}{+0.2092}
\newcommand{\DAGFoundationBoundaryF}{0.0366}

\newcommand{\DAGAllDocumentFoundationAP}{0.7923}
\newcommand{\DAGAllDocumentMatchedAP}{0.6673}
\newcommand{\DAGAllDocumentDelta}{+0.1250}
\newcommand{\DAGAllDocumentLower}{+0.1212}
\newcommand{\DAGAllDocumentUpper}{+0.1288}
\newcommand{\DAGAllDocumentSeeds}{4/5}

\newcommand{\GridCellCount}{9}
\newcommand{\GridHeadCount}{45}

\newcommand{\GridPositiveSeedContrasts}{45}
\newcommand{\GridAdaAnchorAP}{0.7903}
\newcommand{\GridAdaQwenAP}{0.8947}
\newcommand{\GridAdaQwenDelta}{+0.1044}
\newcommand{\GridAdaGraniteAP}{0.8879}
\newcommand{\GridAdaGraniteDelta}{+0.0977}
\newcommand{\GridAdaSmolAP}{0.9028}
\newcommand{\GridAdaSmolDelta}{+0.1126}
\newcommand{\GridDebertaAnchorAP}{0.8760}
\newcommand{\GridDebertaQwenAP}{0.8997}
\newcommand{\GridDebertaQwenDelta}{+0.0237}
\newcommand{\GridDebertaGraniteAP}{0.9021}
\newcommand{\GridDebertaGraniteDelta}{+0.0261}
\newcommand{\GridDebertaSmolAP}{0.9191}
\newcommand{\GridDebertaSmolDelta}{+0.0431}
\newcommand{\GridRobertaAnchorAP}{0.7601}
\newcommand{\GridRobertaQwenAP}{0.8344}
\newcommand{\GridRobertaQwenDelta}{+0.0743}
\newcommand{\GridRobertaGraniteAP}{0.8335}
\newcommand{\GridRobertaGraniteDelta}{+0.0734}
\newcommand{\GridRobertaSmolAP}{0.8605}
\newcommand{\GridRobertaSmolDelta}{+0.1004}

\newcommand{\DAGGridPositiveCICells}{9}
\newcommand{\DAGGridPositiveSeedEffects}{42}

\newcommand{\DAGGridAdaAnchorAP}{0.6137}
\newcommand{\DAGGridAdaQwenAP}{0.8230}
\newcommand{\DAGGridAdaQwenDelta}{+0.2092}

\newcommand{\DAGGridAdaGraniteAP}{0.7789}
\newcommand{\DAGGridAdaGraniteDelta}{+0.1652}

\newcommand{\DAGGridAdaSmolAP}{0.7637}
\newcommand{\DAGGridAdaSmolDelta}{+0.1499}

\newcommand{\DAGGridDebertaAnchorAP}{0.8317}
\newcommand{\DAGGridDebertaQwenAP}{0.8460}
\newcommand{\DAGGridDebertaQwenDelta}{+0.0144}

\newcommand{\DAGGridDebertaGraniteAP}{0.8481}
\newcommand{\DAGGridDebertaGraniteDelta}{+0.0165}

\newcommand{\DAGGridDebertaSmolAP}{0.8369}
\newcommand{\DAGGridDebertaSmolDelta}{+0.0052}

\newcommand{\DAGGridRobertaAnchorAP}{0.6248}
\newcommand{\DAGGridRobertaQwenAP}{0.7806}
\newcommand{\DAGGridRobertaQwenDelta}{+0.1558}

\newcommand{\DAGGridRobertaGraniteAP}{0.7274}
\newcommand{\DAGGridRobertaGraniteDelta}{+0.1026}

\newcommand{\DAGGridRobertaSmolAP}{0.6632}
\newcommand{\DAGGridRobertaSmolDelta}{+0.0384}

\title{FoundationLoc: Decision-Anchored Output-Space Fusion of\\
Heterogeneous Foundations for AI-Text Localization}

\name{\shortstack[c]{Zhuoqun Wu$^{1,*}$, Yuhan Rui$^{2,*}$\\
Kuangzhi Ge$^{3}$, Zijie Nie$^{1}$, Xiaowei Chi$^{4,\dagger}$}\thanks{This work has been submitted to the IEEE for possible publication. Copyright may be transferred without notice, after which this version may no longer be accessible.}}
\address{$^{1}$Fuzhou University \quad
$^{2}$Southern University of Science and Technology\\
$^{3}$Peking University \quad $^{4}$The Hong Kong University of Science and Technology\\
$^{*}$Equal contribution \quad $^{\dagger}$Corresponding author}

\begin{document}
\ninept
\finalhyphendemerits=1000000
\maketitle

\begin{abstract}
AI-text localization must combine a semantic sentence decision with token-level
generation evidence, although the two signals use different representations and
resolutions.  \method keeps a frozen semantic sentence logit as the output
anchor and learns a contextual additive correction from surprisal, entropy, and
rank traces produced by a causal language model.  The traces stay on the
causal model's native token grid until deterministic pooling to sentence units;
no token-to-token alignment between foundations is required.  Zero-initializing
the residual head makes the initial region logit equal to the semantic logit,
while shared context also predicts boundaries.  On VisualNews, \method reaches
\FoundationAP{} sentence AP, improving ordered-depth hidden fusion by
\FoundationDualDelta{} AP (95\% CI
[\FoundationDualLower,\FoundationDualUpper]).  Without fitting on the target
domain, the pre-specified AdaLoc--Qwen configuration reaches \DAGFoundationAP{}
AP on the scientific-domain DAGPap24 benchmark.  Complete $3\!\times\!3$
evaluations show gains across three semantic anchors and three causal language
models on both datasets.
\end{abstract}


\section{Introduction}

Generated passages are increasingly interleaved with human writing, so a useful
detector must identify generated sentences and authorship transitions
\cite{zhang2024localization,jiang2025sendetex,tolstykh2026gigacheck} under
generator and domain shift \cite{wang2024semevaltask8}.  Realistic human--AI
writing workflows further broaden this detection setting \cite{dycke2026aitdna}.
Contextual semantic encoders are aligned with sentence units, whereas causal
language models expose likelihood, rank, curvature, and sequential signals on
their own token grids \cite{mitchell2023detectgpt,bao2024fastdetectgpt,
hans2024binoculars,wang2023seqxgpt}.

The challenge is to combine these signals. Probability traces alone omit the
semantic decision; feature fusion must reconcile representations and resolutions,
while fixed score averaging cannot adapt to document context.  We ask whether
causal evidence can refine a semantic sentence decision while retaining
separate model representations and tokenizers.

Our key idea is to preserve the semantic decision as an explicit output term.
The frozen semantic sentence logit remains the prediction to be corrected, while
surprisal, entropy, and rank from a causal proxy are temporally encoded,
mapped to the sentence lattice, and used to predict a document-conditioned
correction.  The correction head is initialized to zero, so initial region logits exactly
match the semantic localizer.  Region and boundary heads
share contextual features for sentence scoring and transition localization.

The resulting system, \method, makes three contributions.  First, it formulates
\emph{decision-anchored output-space fusion}: the semantic branch supplies its
task logit, and causal evidence supplies a learned correction, without shared
hidden dimensions or token-to-token correspondence.  Second, it instantiates
this interface as a 0.620M-parameter trainable head whose residual starts at
zero, together with joint sentence/boundary decoding.
Third, it evaluates the interface across probability-only, fixed-fusion,
hidden-fusion, and semantic localizers, crossing three anchors with three causal
fields in complete $3\!\times\!3$ grids over VisualNews and DAGPap24.  The complete grids evaluate the interface across nine semantic--causal
foundation pairings on each dataset, testing whether it remains effective beyond
a single pairing.

\begin{figure*}[t]
  \centering
  \includegraphics[width=0.98\textwidth]{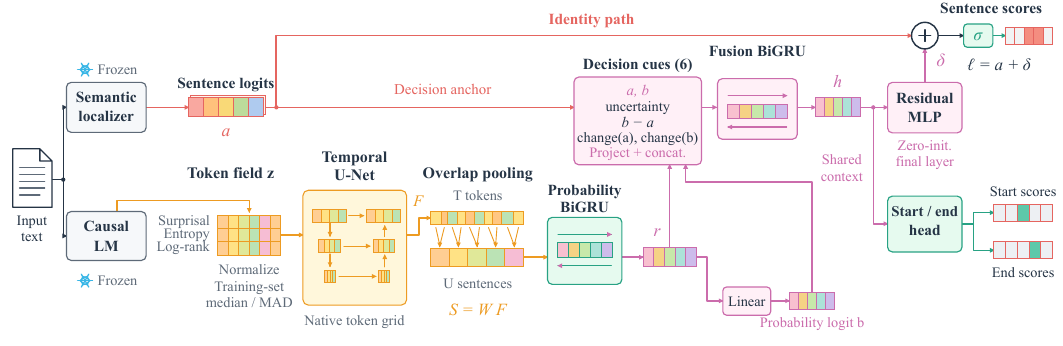}
  \caption{Decision-anchored output-space fusion.  The frozen semantic logit
  $a_u$ follows an explicit identity path.  Causal measurements remain on the
  proxy's native token grid until temporal encoding and deterministic overlap
  pooling place them on the sentence grid.  Shared context $h_u$ drives a
  zero-initialized residual $\delta_u$ and start/end outputs, while the region
  logit remains $\ell_u=a_u+\delta_u$.}
  \label{fig:pipeline}
\end{figure*}

\section{Related Work}

\textit{Probability and sequence signals.} Detection methods use token
probability, rank, and entropy \cite{gehrmann2019gltr},
likelihood curvature \cite{mitchell2023detectgpt,bao2024fastdetectgpt}, and
cross-model or sequential signals \cite{hans2024binoculars,wang2023seqxgpt}.
WaveDetect, SpecDetect, and related signal-processing methods
further organize endpoint probabilities across temporal frequency or scale
\cite{liu2026wavedetect,luo2026specdetect,west2025tdt,ozdas2026dwtfusion}.
This line of work establishes probability traces as useful structured evidence,
but it leaves open how such traces should be attached to a task-aligned dense
decision when tokenization and sentence boundaries differ.

\textit{Dense AI-text localization.} AdaLoc and GigaCheck learn sentence or
span localizers \cite{zhang2024localization,tolstykh2026gigacheck}, while
change-point and sequential models emphasize transitions and inter-sentence
structure \cite{li2026changepoint,luo2026senflow,saiteja2025fine}.
Sci-SpanDet adds section/style graphs, BIO--CRF decoding, and pointer calibration
for scientific text \cite{yin2026scispandet}. SenDetEX and Xie et al. combine
probabilistic measurements with semantic features
\cite{jiang2025sendetex,xie2025integrating}.  SenDetEX uses cross-attention
between token statistics and sentence embeddings.  We instead expose the
semantic task logit as an output anchor and learn a correction from
sentence-pooled causal evidence, preserving the semantic region prediction at
initialization.

\textit{Fusion interfaces.} Fusion of Experts and LogitProd combine
heterogeneous predictors at the output level without sharing hidden features
\cite{wang2024fusing,huang2026logitprod}. Hidden residual and skip constructions
are a standard way to preserve an identity path \cite{he2016deep}. We use these
ideas in a task-specific formulation for dense AI-text localization: the skip
signal is the frozen semantic task logit, the auxiliary evidence stays on its
native token grid until deterministic pooling, and the learned output is
explicitly a contextual correction.

\section{Decision-Anchored Output-Space Fusion}

\subsection{A common decision coordinate}

The input is a document $x$ with $U$ provided sentence units and token-to-unit
alignment matrix $W\in\mathbb{R}^{U\times T}$.  The target vector
$y\in\{0,1\}^{U}$ marks generated units; its discrete derivative defines start
and end transitions.  Two frozen extractors observe the same final document.
A semantic localizer supplies task-aligned sentence logits $a_{1:U}$, while a
causal proxy supplies token distributions $p_t(\cdot)$ from which probability
measurements are computed.  We learn
\begin{equation}
 f_\theta(x)=a+\Delta_\theta(a,z,W),
 \label{eq:problem}
\end{equation}
where $\Delta_\theta$ is the trainable correction to the semantic decision.
Only the task logits and their derived descriptors are passed from the
semantic branch to the correction model.  Causal features retain their native
token grid until pooling onto sentence units.  Each causal proxy has its own
token-to-sentence map $W$; no cross-foundation token correspondence is needed.

\subsection{Semantic decision anchor}

Let a document contain provided sentence units $u=1,\ldots,U$.  A frozen
semantic localizer returns logit $a_u$ for each unit.  We retain the logit itself
rather than a high-dimensional hidden field: it is compact, already aligned to
the output grid, and directly expresses the decision to be corrected.  From it
we derive label-free local descriptors---uncertainty
$4\sigma(a_u)(1-\sigma(a_u))$ and neighboring logit change---without changing
the semantic prediction.  This role assignment supports an exact semantic warm
start; our interface ablation compares scalar and hidden alternatives under
cross-dataset transfer.

\subsection{Native-grid causal probability field}

For each observed token $x_t$, a frozen causal proxy produces
\begin{equation}
 z_t=\left[-\log p_t(x_t),\ H(p_t),\
 \log\!\left(1+\operatorname{rank}_{p_t}x_t\right)\right].
 \label{eq:trace}
\end{equation}
Training-corpus median/MAD statistics normalize the three channels.  A
three-level temporal U-Net maps $z_{1:T}$ to token features.  Deterministic
token-to-sentence overlap weights pool these features onto the semantic grid, and a
bidirectional GRU contextualizes the complete sentence sequence.  This gives
probability features $r_u$ and an auxiliary probability-only logit $b_u$.

The interaction is organized around four cues---semantic confidence, causal
evidence, their disagreement, and local variation.  The two projected feature
streams are concatenated with six scalar descriptors: the raw logits $a_u$ and
$b_u$, semantic uncertainty, $b_u-a_u$, and local changes of both logits.  In
the scalar configuration, semantic evidence enters through this raw-logit path
rather than a high-dimensional field.  A second bidirectional GRU produces
$h_u$.  The final region
logit is
\begin{equation}
 \ell_u=a_u+\delta_u, \qquad \delta_u=R(h_u),
 \label{eq:residual}
\end{equation}
where $R$ is a two-layer residual head.  Its last affine layer is initialized
to zero, giving $\ell_u=a_u$ exactly at step zero.  The correction
$\delta_u$ depends on surrounding sentences and local disagreement, while
$a_u$ remains an explicit output summand.  Semantic uncertainty is one of
the residual's input descriptors, not a multiplicative gate.

This equality is a region-level initialization property; it does not imply that
the auxiliary probability or boundary outputs match those of the semantic
localizer.

A two-channel transition head on $h_u$ predicts starts and ends.  The semantic
localizer and causal proxy remain frozen; only the 0.620M-parameter localizer
is trained with the joint objective.

\subsection{Optimization and dense outputs}

For valid sentence units $\mathcal U$, the objective is
\begin{equation}
 \mathcal L=\mathcal L_{\rm BCE}(\ell,y)+0.5\mathcal L_{\rm Dice}(\ell,y)
 +0.2\mathcal L_{\rm prob}(b,y)+0.2\mathcal L_{\rm bdry}.
 \label{eq:loss}
\end{equation}
The first two terms supervise sentence classification and region overlap.  The auxiliary
probability loss keeps $b_u$ predictive without the semantic prior, and the
two-channel boundary loss applies positive weight 3 to sparse start/end
targets.  At inference, $\sigma(\ell_u)$ scores sentences; the maximum adjacent
start/end probability scores each interface.  Shared context $h_u$ supplies
a common representation for sentence decisions and transition localization.

\begin{table*}[!t]
  \centering
  \tableformat
  \caption{VisualNews same-roster evidence ladder.  AP averages the one- to
  three-segment conditions; B-F1 uses validation thresholds.  Params are
  trainable task-model millions, excluding frozen extractors.  Fixed means have
  no learned fusion.  $\diamond$: same-Qwen adaptation; $\dagger$: released
  unmatched system; $\clubsuit$: complete GoodNews-trained GigaCheck recipe
  (7.974M localization head);
  $\ddagger$: three-seed stream; $\star$: matched control.}
  \label{tab:baselines}
  \setlength{\tabcolsep}{7pt}
  \renewcommand{\arraystretch}{0.96}
  \sbox{\baselinetablebox}{%
  \begin{tabular}{lccrrr}
    \toprule
    \rowcolor{tablelavender}
    \textbf{Method} & \begin{tabular}[c]{@{}c@{}}\textbf{Semantic}\\\textbf{prior}\end{tabular}
           & \begin{tabular}[c]{@{}c@{}}\textbf{Probability}\\\textbf{evidence}\end{tabular}
           & \begin{tabular}[c]{@{}c@{}}\textbf{Params}\\\textbf{(M)} $\downarrow$\end{tabular}
           & \begin{tabular}[c]{@{}c@{}}\textbf{Sentence}\\\textbf{AP} $\uparrow$\end{tabular}
           & \begin{tabular}[c]{@{}c@{}}\textbf{Boundary}\\\textbf{F1} $\uparrow$\end{tabular} \\
    \midrule
    \multicolumn{6}{l}{\textit{External and sequence localizers}} \\
    \textbf{SeqXGPT-style$^{\diamond}$} & --- & final sequence & \SeqXGPTStyleParams & \SeqXGPTStyleAP & --- \\
    \textbf{RoBERTa--BiGRU--CRF} & learned & --- & \RoBERTaCRFParams & \RoBERTaCRFAP & \RoBERTaCRFBoundaryF \\
    \textbf{AdaLoc$^{\dagger}$} & learned & --- & \AdaLocParams & \AdaLocAP & --- \\
    \textbf{GigaCheck$^{\clubsuit}$} & Mistral-7B & span queries & \GigaFairParams & \GigaFairVisualAP & --- \\
    \textbf{DeBERTa--BiLSTM--CRF} & learned & --- & \DeBERTaCRFParams & \DeBERTaCRFAP & \DeBERTaCRFBoundaryF \\
    \midrule
    \multicolumn{6}{l}{\textit{Probability representation controls}} \\
    \textbf{Final-probability field} & --- & final & \FieldParams & \FinalOnlyAP & \FinalOnlyBoundaryF \\
    \textbf{Order-independent depth set} & --- & unordered layers & \FieldParams & \DepthSetAP & \DepthSetBoundaryF \\
    \textbf{Tuned-Lens predictive field} \cite{belrose2023tunedlens} & --- & calibrated layers & \TunedLensParams & \TunedLensAP & \TunedLensBoundaryF \\
    \textbf{Predictive field} & --- & ordered depth & \FieldParams & \PredictiveAP & \PredictiveBoundaryF \\
    \midrule
    \multicolumn{6}{l}{\textit{Static and learned semantic--probability fusion}} \\
    \textbf{Fixed probability mean} & scalar prob. & contextual prob. & \FieldParams & \ProbabilityMeanAP & --- \\
    \textbf{Fixed logit mean} & scalar logit & contextual logit & \FieldParams & \LogitMeanAP & --- \\
    \textbf{Semantic + final probability$^{\ddagger}$} & hidden field & final & \DualParams & \OrdinaryDualAP & --- \\
    \textbf{Semantic + repeated final$^{\star}$} & hidden field & repeated final & \DualParams & \SemanticRepeatedAP & \SemanticRepeatedBoundaryF \\
    \textbf{Ordered-depth hidden fusion} & hidden field & ordered depth & \DualParams & \underline{\DualAP} & \underline{\DualBoundaryF} \\
    \rowcolor{tablelavender}
    \textbf{\method} & scalar logit & contextual residual & \FoundationParams & \textbf{\FoundationAP} & \textbf{\FoundationBoundaryF} \\
    \bottomrule
  \end{tabular}}%
  \global\foundationtablewidth=\wd\baselinetablebox
  \usebox{\baselinetablebox}
\end{table*}
\begin{table*}[!t]
  \centering
  \tableformat
  \caption{Complete foundation interface grid across datasets.  Each cell reports
  five-seed sentence AP and gain over the row's frozen semantic anchor,
  AP~($\Delta$anchor).  Each foundation pair has five independently trained
  GoodNews heads and its own native-token alignment.
  \textsuperscript{\dag}The pre-specified DAGPap24 primary configuration;
  the remaining DAGPap24 cells are a subsequent complete-grid replication.}
  \label{tab:foundation-grid}
  \setlength{\tabcolsep}{6pt}
  \begin{tabularx}{\foundationtablewidth}{lc*{3}{>{\centering\arraybackslash}X}}
    \toprule
    & & \multicolumn{3}{c}{\textbf{Causal foundation}} \\
    \cmidrule(lr){3-5}
    \rowcolor{tablelavender}
    \textbf{Semantic foundation} & \textbf{Anchor AP} & \textbf{Qwen-0.5B} & \textbf{Granite-350M} & \textbf{SmolLM2-360M} \\
    \midrule
    \multicolumn{5}{l}{\textbf{(a) VisualNews}} \\
    \textbf{AdaLoc} & \GridAdaAnchorAP & \GridAdaQwenAP{} (\GridAdaQwenDelta) & \GridAdaGraniteAP{} (\GridAdaGraniteDelta) & \GridAdaSmolAP{} (\GridAdaSmolDelta) \\
    \textbf{DeBERTa--CRF} & \GridDebertaAnchorAP & \GridDebertaQwenAP{} (\GridDebertaQwenDelta) & \GridDebertaGraniteAP{} (\GridDebertaGraniteDelta) & \GridDebertaSmolAP{} (\GridDebertaSmolDelta) \\
    \textbf{RoBERTa--CRF} & \GridRobertaAnchorAP & \GridRobertaQwenAP{} (\GridRobertaQwenDelta) & \GridRobertaGraniteAP{} (\GridRobertaGraniteDelta) & \GridRobertaSmolAP{} (\GridRobertaSmolDelta) \\
    \midrule
    \multicolumn{5}{l}{\textbf{(b) DAGPap24}} \\
    \textbf{AdaLoc} & \DAGGridAdaAnchorAP & \DAGGridAdaQwenAP{} (\DAGGridAdaQwenDelta)\textsuperscript{\dag} & \DAGGridAdaGraniteAP{} (\DAGGridAdaGraniteDelta) & \DAGGridAdaSmolAP{} (\DAGGridAdaSmolDelta) \\
    \textbf{DeBERTa--CRF} & \DAGGridDebertaAnchorAP & \DAGGridDebertaQwenAP{} (\DAGGridDebertaQwenDelta) & \DAGGridDebertaGraniteAP{} (\DAGGridDebertaGraniteDelta) & \DAGGridDebertaSmolAP{} (\DAGGridDebertaSmolDelta) \\
    \textbf{RoBERTa--CRF} & \DAGGridRobertaAnchorAP & \DAGGridRobertaQwenAP{} (\DAGGridRobertaQwenDelta) & \DAGGridRobertaGraniteAP{} (\DAGGridRobertaGraniteDelta) & \DAGGridRobertaSmolAP{} (\DAGGridRobertaSmolDelta) \\
    \bottomrule
  \end{tabularx}
\end{table*}

\section{Experiments}

\subsection{Protocol}

\noindent\textbf{Training data.} We train on 10,000 documents generated with GPT-2 XL
from GoodNews \cite{biten2019goodnews}, using a fixed 9,000/1,000
source-document split and the released sentence units \cite{zhang2024localization}.
Our evaluation uses 29,994 mixed documents derived from VisualNews
\cite{liu2021visualnews}: 9,998 source families with one to three generated
segments.  The semantic prior
is the released GoodNews-trained AdaLoc checkpoint, kept frozen throughout.  Qwen2.5-0.5B at revision
\texttt{060db649} supplies FP32 surprisal, entropy, and rank traces
\cite{yang2024qwen25}.  Localizer training uses BF16, width 64 for the
probability path, width 96 for fusion, AdamW for at most 30 epochs, and early
stopping on validation sentence AP.

\noindent\textbf{Independent-domain evaluation.} DAGPap24 provides 5,000 scientific
documents with four official token classes
\cite{chamezopoulos2024dagpap24}.  Human and NLTK-synonym tokens map to the
negative class; ChatGPT-rewrite and T5-summary tokens map to positive.  A
deterministic sentence is positive iff any overlapping official token is
positive.  The primary DAGPap24 estimand pools 1,268,222 valid project-derived
sentence units from 4,236 mixed-label documents; the remaining 764 all-negative
documents enter a secondary all-document analysis.  A source audit found no exact training overlap.  Every
system uses the same frozen roster and causal-validity mask, without DAGPap24
fitting, selection, or calibration.  AdaLoc--Qwen is pre-specified; each of the
other eight pairs uses five GoodNews-only heads under the same protocol.

\noindent\textbf{Metrics and statistics.} Sentence AP is the primary metric:
segment-equal on VisualNews and pooled over mixed documents on DAGPap24.
Boundary F1 is a secondary metric, pooled across
adjacent provided-sentence interfaces, using a label-change target, the maximum
of left-end and right-start probabilities, and a GoodNews-selected threshold.
Main learned systems use seeds 13, 21, 42, 55, and 89.  Cellwise paired
intervals use 5,000 shared family/document bootstraps (seed 2027), with the five
fixed-seed contrasts averaged in each draw.

\noindent\textbf{Foundation grid.} For each row, the complete foundation-grid test freezes the released AdaLoc stream
or the fixed seed-13 GoodNews CRF stream and crosses it with Qwen2.5-0.5B,
Granite-4.0-H-350M, and SmolLM2-360M probability fields.  Each of the nine
foundation pairs trains five new residual heads (\GridHeadCount{} in total),
while each causal foundation retains its tokenizer, native token grid, and
train-only robust scaler; all pairs use the identical sentence roster
\cite{yang2024qwen25,ibm2025granite4nano,allal2025smollm2}.
Each row shares one fixed anchor; Table~\ref{tab:baselines} averages five CRF
runs.

The fixed fusion controls combine AdaLoc predictions with those of an
independently trained probability-only localizer.  Probability mean averages
these two probabilities; logit mean averages their logits.  Ordered-depth
hidden fusion trains a local decoder over the same frozen AdaLoc and Qwen
extractors as \method.  It combines a high-dimensional semantic field with
ordered token-by-depth probability features and shares context for region and
boundary decoding.  A separate scalar-versus-hidden input ablation is in
Sec.~\ref{sec:semantic-ablation}.

All systems in Table~\ref{tab:baselines} use the same 29,994-document,
944,303-sentence VisualNews roster.  The CRF baselines are retrained on
GoodNews with lossless chunking; checkpoint selection and decision thresholds
use GoodNews validation.
For GigaCheck, we execute its complete released recipe on GoodNews: LoRA-tune
and merge the Mistral proxy, freeze it, then train five independent official
DETR heads for 150 epochs each.  The heads share the adapted, frozen proxy;
the reported 7.974M parameters count only the localization head, not the earlier
LoRA fitting.  Each sentence takes the maximum query
confidence weighted by the fraction of its characters covered by that query
span; selection is GoodNews-only.

\begin{table}[t]
  \centering
  \tableformat
  \caption{Five-seed paired VisualNews contrasts.  Every AP effect is positive
  in 5/5 seeds.  Fixed means have no trainable fusion module.}
  \label{tab:effects}
  \setlength{\tabcolsep}{4.5pt}
  \begin{tabular}{lc>{\centering\arraybackslash}p{70pt}}
    \toprule
    \rowcolor{tablelavender}
    \textbf{Reference} & \textbf{AP} & \textbf{\boldmath$\Delta$AP [95\% CI]} \\
    \midrule
    \textbf{Ordered-depth hidden} & \DualAP & \begin{tabular}[c]{@{}c@{}}\FoundationDualDelta\\[-1pt]\mbox{[\FoundationDualLower,\FoundationDualUpper]}\end{tabular} \\
    \addlinespace[2pt]
    \textbf{Fixed logit mean} & \LogitMeanAP & \begin{tabular}[c]{@{}c@{}}\FoundationLogitDelta\\[-1pt]\mbox{[\FoundationLogitLower,\FoundationLogitUpper]}\end{tabular} \\
    \addlinespace[2pt]
    \textbf{Fixed probability mean} & \ProbabilityMeanAP & \begin{tabular}[c]{@{}c@{}}\FoundationProbabilityDelta\\[-1pt]\mbox{[\FoundationProbabilityLower,\FoundationProbabilityUpper]}\end{tabular} \\
    \bottomrule
  \end{tabular}
\end{table}

\subsection{Main results}

\noindent\textbf{Effectiveness against strong alternatives.} On the shared
VisualNews roster, \method reaches \FoundationAP{} sentence AP
(Table~\ref{tab:baselines}).  Against ordered-depth hidden fusion---the
strongest learned alternative under the same frozen extractors---it gains
\FoundationDualDelta{} AP (95\% CI
[\FoundationDualLower,\FoundationDualUpper]), with all five seeds positive.
The contextual residual also outperforms fixed probability and logit means
(Table~\ref{tab:effects}), showing that it uses document context beyond score
averaging.

\noindent\textbf{Independent-domain sentence ranking.} On DAGPap24, the pre-specified
AdaLoc--Qwen configuration reaches \DAGFoundationAP{} AP, improving its frozen
AdaLoc semantic anchor by \DAGFoundationAdaDelta{}; relative to the
ordered-depth hidden-fusion control (\DAGMatchedAP{} AP), the gain is \DAGFoundationMatchedDelta{}
(95\% CI [\DAGFoundationMatchedLower,\DAGFoundationMatchedUpper]).  The benefit
therefore extends beyond the news domain used for training.

\noindent\textbf{Boundary behavior and scope.} Shared context also improves
transition decoding: VisualNews reaches \FoundationBoundaryF{} boundary F1
(\FoundationBoundaryDelta{} over hidden fusion; four of five seeds positive).
The DAGPap24 primary reaches only \DAGFoundationBoundaryF{} boundary F1 at the
frozen GoodNews threshold.  Its sentence-ranking gains therefore do not imply
reliable cross-domain boundary localization.

\subsection{A complete foundation interface grid}

Table~\ref{tab:foundation-grid} crosses three frozen semantic anchors
with three independently scored causal fields.  Across VisualNews, all
\GridCellCount{} means and \GridPositiveSeedContrasts{}/\GridHeadCount{}
seed contrasts improve their anchors with positive CIs; on DAGPap24, all
\DAGGridPositiveCICells{} CIs and \DAGGridPositiveSeedEffects{} of 45 seed
effects are positive.  SmolLM2 leads VisualNews; DAGPap24 favors Qwen for the AdaLoc and
RoBERTa anchors but Granite for DeBERTa, so no single causal model dominates.
Pooling all 5,000 DAGPap24 documents yields
\DAGAllDocumentFoundationAP{} versus \DAGAllDocumentMatchedAP{} AP
(\DAGAllDocumentDelta{}, 95\% CI
[\DAGAllDocumentLower,\DAGAllDocumentUpper];
\DAGAllDocumentSeeds{} positive seeds); the mixed-document estimand remains
primary.

\subsection{Scalar versus hidden semantic inputs}
\label{sec:semantic-ablation}

\begin{figure}[t]
  \centering
  \includegraphics[width=\columnwidth]{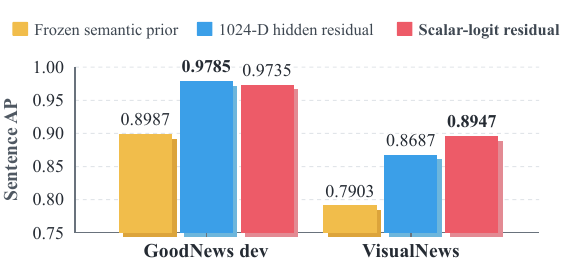}
  \caption{Semantic-interface ablation: five-seed mean sentence AP on GoodNews
  development and VisualNews test.  Bold values mark the best result on each
  dataset; the AP axis starts at 0.75.  Neither frozen extractor is adapted on
  VisualNews.}
  \label{fig:prior}
\end{figure}

We replace the scalar semantic input with AdaLoc's frozen 1024-D hidden field.
This raises five-seed GoodNews development AP from \GoodNewsFoundationAP{} to
\GoodNewsHiddenAP{}, but reaches only \HiddenFieldAP{} on VisualNews.
The scalar input gains +\ScalarMinusHidden{} AP on VisualNews, with a 95\% CI
of [\ScalarHiddenLower,\ScalarHiddenUpper] and positive contrasts in
\ScalarHiddenSeeds{} seeds (Fig.~\ref{fig:prior}).  The hidden input fits
GoodNews better, whereas the scalar interface transfers better under this
matched protocol.  A matched anchor--initialization factorial found no stable
AP advantage for the explicit anchor or zero initialization, so we treat both
as interface choices rather than causal explanations.

At a common 0.5 region threshold, the residual yields a mean net
\NetCorrectedUnitsMean{} corrected AdaLoc decisions, favorable in every seed.

\subsection{Compact interface and modular deployment}

With cached evidence, FoundationLoc trains a 0.620M head (0.537M for hidden
fusion; 184.8M for the strongest CRF), excluding frozen extractors.  Each
semantic--causal pair trains its own head and retains its native token grid,
without shared hidden dimensions or token-to-token alignment.

\section{Conclusion}

\method refines a frozen semantic sentence logit with contextual corrections
from native-grid causal evidence.  On VisualNews and DAGPap24, it improves
sentence ranking across semantic and causal backbones.  The scalar interface
transfers better than the hidden input under the tested protocol, supporting
this decision-space interface for the evaluated foundations.

\clearpage

\section*{\centering\normalsize\MakeUppercase{Acknowledgment}}

No funding was received for conducting this study.  The authors have no
relevant financial or nonfinancial interests to disclose.

\section*{\centering\normalsize\MakeUppercase{Compliance with Ethical Standards}}

This computational study used public text benchmarks and involved no human or
animal subjects; ethical approval was not required.


\begin{thebibliography}{10}

\bibitem{zhang2024localization}
Z.~Zhang, W.~Qin, and B.~Plummer,
\newblock ``Machine-generated text localization,''
\newblock in {\em Findings of ACL}, 2024, pp. 8357--8371.

\bibitem{jiang2025sendetex}
L.~Jiang, D.~Wu, and X.~Zheng,
\newblock ``{SenDetEX}: Sentence-level {AI}-generated text detection for
  human-{AI} hybrid content via style and context fusion,''
\newblock in {\em Proceedings of EMNLP}, 2025, pp. 5287--5302.

\bibitem{tolstykh2026gigacheck}
I.~Tolstykh, A.~Tsybina, S.~Yakubson, A.~Gordeev, V.~Dokholyan, and
  M.~Kuprashevich,
\newblock ``{GigaCheck}: Detecting {LLM}-generated content via object-centric
  span localization,''
\newblock in {\em Findings of ACL}, 2026, pp. 4349--4364.

\bibitem{wang2024semevaltask8}
Y.~Wang et~al.,
\newblock ``{SemEval}-2024 task 8: Multidomain, multimodel and multilingual
  machine-generated text detection,''
\newblock in {\em Proceedings of SemEval}, 2024, pp. 2057--2079.

\bibitem{dycke2026aitdna}
N.~Dycke, M.~Sakharova, N.~Daheim, and I.~Gurevych,
\newblock ``{'Your AI Text is not Mine'}: Redefining and evaluating
  {AI}-generated text detection under realistic assumptions,''
\newblock {\em arXiv preprint arXiv:2606.04906}, 2026.

\bibitem{mitchell2023detectgpt}
E.~Mitchell, Y.~Lee, A.~Khazatsky, C.~D. Manning, and C.~Finn,
\newblock ``{DetectGPT}: Zero-shot machine-generated text detection using
  probability curvature,''
\newblock in {\em Proceedings of ICML}, 2023, vol. 202 of {\em Proceedings of
  Machine Learning Research}, pp. 24950--24962.

\bibitem{bao2024fastdetectgpt}
G.~Bao, Y.~Zhao, Z.~Teng, L.~Yang, and Y.~Zhang,
\newblock ``{Fast-DetectGPT}: Efficient zero-shot detection of
  machine-generated text via conditional probability curvature,''
\newblock in {\em International Conference on Learning Representations}, 2024.

\bibitem{hans2024binoculars}
A.~Hans et~al.,
\newblock ``Spotting {LLM}s with binoculars: Zero-shot detection of
  machine-generated text,''
\newblock in {\em Proceedings of the 41st International Conference on Machine
  Learning}, 2024, vol. 235 of {\em Proceedings of Machine Learning Research},
  pp. 17519--17537.

\bibitem{wang2023seqxgpt}
P.~Wang, L.~Li, K.~Ren, B.~Jiang, D.~Zhang, and X.~Qiu,
\newblock ``{SeqXGPT}: Sentence-level {AI}-generated text detection,''
\newblock in {\em Proceedings of EMNLP}, 2023, pp. 1144--1156.

\bibitem{gehrmann2019gltr}
S.~Gehrmann, H.~Strobelt, and A.~M. Rush,
\newblock ``{GLTR}: Statistical detection and visualization of generated
  text,''
\newblock in {\em Proceedings of ACL: System Demonstrations}, 2019, pp.
  111--116.

\bibitem{liu2026wavedetect}
Z.~Liu, K.~Qin, L.~He, and Y.~Xu,
\newblock ``{WaveDetect}: Robust framework for machine-generated text detection
  via wavelet transform,''
\newblock in {\em Findings of ACL}, 2026, pp. 8712--8727.

\bibitem{luo2026specdetect}
H.~Luo et~al.,
\newblock ``{SpecDetect}: Simple, fast, and training-free detection of
  {LLM}-generated text via spectral analysis,''
\newblock in {\em Proceedings of the AAAI Conference on Artificial
  Intelligence}, 2026, vol.~40, pp. 32356--32364.

\bibitem{west2025tdt}
A.~West et~al.,
\newblock ``{AI}-generated text is non-stationary: Detection via temporal
  tomography,''
\newblock {\em arXiv preprint arXiv:2508.01754}, 2025.

\bibitem{ozdas2026dwtfusion}
M.~B. {\"O}zda{\c{s}} and M.~Osmano{\u{g}}lu,
\newblock ``{DWT-Fusion}: A signal-based framework for training-free
  {LLM}-generated text detection,''
\newblock {\em arXiv preprint arXiv:2607.22026}, 2026.

\bibitem{li2026changepoint}
M.~Li, J.~Zhu, J.~Li, and C.~Shi,
\newblock ``Segmenting human--{LLM} co-authored text via change point
  detection,''
\newblock {\em arXiv preprint arXiv:2605.03723}, 2026.

\bibitem{luo2026senflow}
J.~Luo, Y.~Sun, D.-T. Peng, and G.~Pei,
\newblock ``{SenFlow}: Inter-sentence flow modeling for {AI}-generated text
  detection in hybrid documents,''
\newblock {\em arXiv preprint arXiv:2606.18946}, 2026.

\bibitem{saiteja2025fine}
L.~D.~M.~S. {Sai Teja}, A.~Yadagiri, P.~Pakray, C.~Chunka, and M.~S. Vardhan,
\newblock ``Fine-grained detection of {AI}-generated text using sentence-level
  segmentation,''
\newblock in {\em Proceedings of IJCNLP--AACL}, 2025, pp. 814--828.

\bibitem{yin2026scispandet}
Z.~Yin and S.~Wang,
\newblock ``Span-level detection of {AI}-generated scientific text via
  contrastive learning and structural calibration,''
\newblock {\em Knowledge-Based Systems}, vol. 334, Art. no. 115123, 2026.

\bibitem{xie2025integrating}
J.~Xie, Y.~Yu, and W.~Gao,
\newblock ``Integrating probabilistic and semantic features for {AI}-generated
  text localization,''
\newblock in {\em 2025 International Conference on Artificial Intelligence,
  Human-Computer Interaction and Natural Language Processing (ICAHN)}. 2025,
  pp. 1--4, IEEE.

\bibitem{wang2024fusing}
H.~Wang, F.~M. Polo, Y.~Sun, S.~Kundu, E.~P. Xing, and M.~Yurochkin,
\newblock ``Fusing models with complementary expertise,''
\newblock in {\em The Twelfth International Conference on Learning
  Representations}, 2024.

\bibitem{huang2026logitprod}
G.~Huang et~al.,
\newblock ``Plug-and-play logit fusion for heterogeneous pathology foundation
  models,''
\newblock {\em arXiv preprint arXiv:2604.07779}, 2026.

\bibitem{he2016deep}
K.~He, X.~Zhang, S.~Ren, and J.~Sun,
\newblock ``Deep residual learning for image recognition,''
\newblock in {\em Proceedings of the IEEE Conference on Computer Vision and
  Pattern Recognition}, 2016, pp. 770--778.

\bibitem{belrose2023tunedlens}
N.~Belrose et~al.,
\newblock ``Eliciting latent predictions from transformers with the tuned
  lens,''
\newblock {\em arXiv preprint arXiv:2303.08112}, 2023.

\bibitem{biten2019goodnews}
A.~F. Biten, L.~G{\'o}mez, M.~Rusi{\~n}ol, and D.~Karatzas,
\newblock ``Good news, everyone! context driven entity-aware captioning for
  news images,''
\newblock in {\em Proceedings of the IEEE/CVF Conference on Computer Vision and
  Pattern Recognition}, 2019, pp. 12466--12475.

\bibitem{liu2021visualnews}
F.~Liu, Y.~Wang, T.~Wang, and V.~Ordonez,
\newblock ``Visual news: Benchmark and challenges in news image captioning,''
\newblock in {\em Proceedings of EMNLP}, 2021, pp. 6761--6771.

\bibitem{yang2024qwen25}
{Qwen Team},
\newblock ``{Qwen2.5} technical report,''
\newblock {\em arXiv preprint arXiv:2412.15115}, 2024.

\bibitem{chamezopoulos2024dagpap24}
S.~Chamezopoulos, D.~Herrmannova, A.~de~Waard, D.~Rosati, and Y.~Kashnitsky,
\newblock ``Overview of the {D}ag{P}ap24 shared task on detecting automatically
  generated scientific papers,''
\newblock in {\em Proceedings of the Fourth Workshop on Scholarly Document
  Processing}. 2024, pp. 7--11, Association for Computational Linguistics.

\bibitem{ibm2025granite4nano}
{IBM Granite Team},
\newblock ``{Granite 4.0 H 350M Base} model card,'' Hugging Face,
  \url{https://huggingface.co/ibm-granite/granite-4.0-h-350m-base}, 2025.

\bibitem{allal2025smollm2}
L.~{Ben Allal} et~al.,
\newblock ``{SmolLM2}: When smol goes big---data-centric training of a fully open
  small language model,''
\newblock in {\em Proceedings of COLM}, 2025.

\end{thebibliography}
\end{document}